%% file: main.tex
\pdfoutput=1
\documentclass{article}
\usepackage{microtype}
\usepackage{graphicx}
\usepackage{subcaption}
\usepackage{booktabs}
\usepackage{hyperref}
\usepackage{xurl}
\usepackage{xspace}
\usepackage{pifont}

\usepackage{fontawesome5}
\usepackage{pdflscape}
\usepackage{enumitem}

\usepackage[preprint]{icml2027}
\makeatletter
\renewcommand{\Notice@String}{\textit{Preprint.}}
\makeatother
\hypersetup{pdfsubject={},pdfauthor={Jiao Li, Xiaoshuang Huang, Wensen Feng, Xiaolong Jiang, Yao Hu, Jiayin Cai}}
\usepackage{amsmath,amssymb,mathtools,amsthm}
\usepackage[capitalize,noabbrev]{cleveref}
\theoremstyle{plain}
\newtheorem{proposition}{Proposition}
\icmltitlerunning{TrieDecision}
\newcommand{\M}{TrieDecision\xspace}

\begin{document}
\twocolumn[
\icmltitle{TrieDecision: A Hierarchically Decoupled Architecture for Open-Set Multimodal Decisions}
\icmlsetsymbol{equal}{*}

\icmlsetsymbol{corr}{\textdagger}
\begin{icmlauthorlist}
\icmlauthor{Jiao Li}{equal,xhs}
\icmlauthor{Xiaoshuang Huang}{equal,xhs}
\icmlauthor{Wensen Feng}{xhs}
\icmlauthor{Xiaolong Jiang}{xhs}
\icmlauthor{Yao Hu}{xhs}
\icmlauthor{Jiayin Cai}{corr,xhs}
\end{icmlauthorlist}
\vskip 0.04in
{\begin{center}
\footnotesize
\texttt{jiaoli.research@gmail.com},~\texttt{huangxs497@gmail.com},~\texttt{fengwensen1@xiaohongshu.com},\\
~\texttt{laige@xiaohongshu.com},~\texttt{yaoohu@gmail.com},~\texttt{caijy18@tsinghua.org.cn}
\end{center}}
\icmlaffiliation{xhs}{Xiaohongshu Inc}
\icmlcorrespondingauthor{Jiayin Cai}{caijy18@tsinghua.org.cn}
\icmlkeywords{decision models, candidate representations, structured attention, intervention training}
\vskip 0.04in
\begin{center}
{\small
\raisebox{-0.08em}{\faGithub}~\textbf{GitHub:}~\url{https://github.com/TrieDecision/TrieDecision} \\[2pt]
\raisebox{-0.18em}{\includegraphics[height=1.05em]{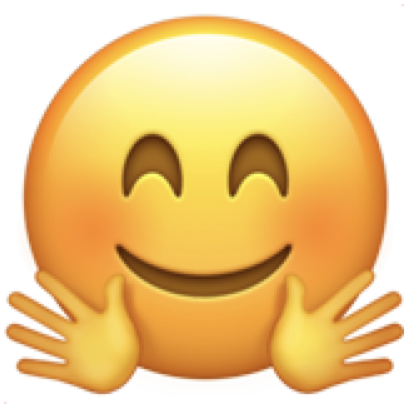}}~\textbf{Hugging Face:}~\url{https://huggingface.co/TrieDecision/TrieDecision-4B}}
\end{center}
\vskip 0.04in
]
\printAffiliationsAndNotice{\icmlEqualContribution\textsuperscript{\textdagger}Corresponding author }
\input{sections/1_abstract}

\input{sections/2_introduction}
\input{sections/3_related_work}
\input{sections/4_method}
\input{sections/5_experiment}

\input{sections/6_conclusion}

\clearpage
\input{sections/appendix}
\end{document}

%% file: sections/1_abstract.tex
\begin{abstract}
High-throughput multimodal decision tasks require single-pass candidate probability estimation rather than slow autoregressive generation.
However, existing decision-making paradigms rely on coarse partitions, causing a fundamental \emph{sharing granularity mismatch} with the natural three-level hierarchy of shared context, multiple questions, and variable candidates in the real world.
By conflating context reuse with representational coupling, they induce unwanted lateral unidirectional flow across sibling questions and competing options while binding probability readout to fixed option symbols in the native language-model head.
To address this, we propose \textbf{\M}, a novel Trie-structured shared-context decision architecture:
(1) \M decouples context, questions, and candidates via inter-level unidirectional progression and intra-block bidirectional interaction, enabling multi-level reuse without upward feedback or lateral mixing;
(2) \M applies symmetric intra-question set interaction and a shared scoring head over candidate representations, naturally bypassing the language-model head for open-vocabulary sets.
Experiments across diverse decision benchmarks confirm that \M consistently improves decision accuracy and inference efficiency.
\end{abstract}

%% file: sections/2_introduction.tex
\section{Introduction}
\label{sec:introduction}

\begin{figure*}[t]
    \centering
    \includegraphics[width=0.95\textwidth]{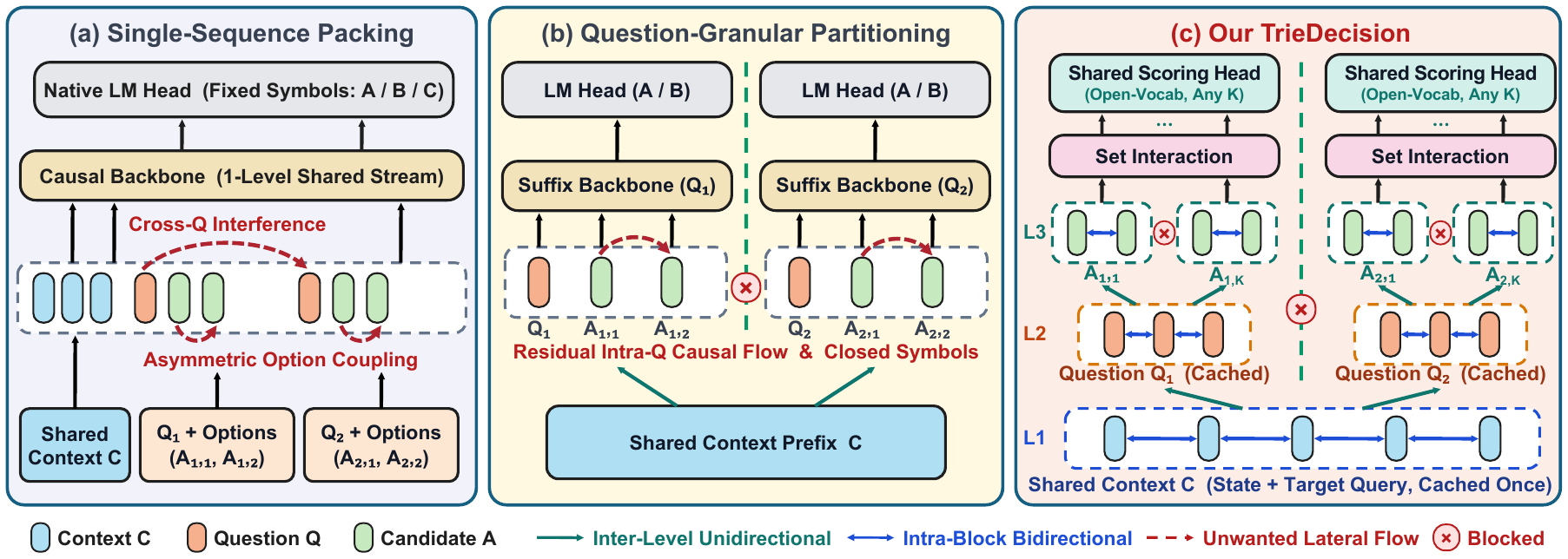}
    \caption{\textbf{Comparison of structured decision paradigms.}
(a) \emph{Single-Sequence Packing} couples questions and options in one causal stream, inducing cross-question and option interference.
(b) \emph{Question-Granular Partitioning} isolates questions but retains intra-question option coupling and closed-symbol LM readout.
(c) \textbf{\M} decouples $C \to Q_i \to A_{i,j}$ with symmetric open-vocabulary scoring.}
    \label{fig:intro}
\end{figure*}

Large multimodal models (LMMs) are increasingly deployed in high-throughput decision scenarios, such as online content moderation, tool invocation, and interactive agent control~\cite{han2024wildguard, koh2024visualwebarena, liu2025toolace}.
Unlike open-ended generation, these applications are inherently structured decision problems: given an input context, one or more questions, and a finite set of alternatives per question, the model outputs a probability distribution over the candidate options to support autonomous execution~\cite{robinson2022leveraging, tang2026typed, duan2026general}.
However, solving such tasks via autoregressive decoding incurs prohibitive token-by-token latency and brittle output parsing.
To overcome these limitations, \emph{System-1 decision models} bypass token-by-token generation and directly read out candidate probabilities in a single forward pass~\cite{li2026jeva, li2026llm, almeida2026jev}.

Building upon this paradigm, recent work on decision models has explored diverse architectural strategies~\cite{WeMMJEV, openai2026decisions}. Concretely, the most direct way to handle multi-question requests in one forward pass is single-sequence packing, as in Intern-Decision~\cite{zhu2026intern}, which concatenates the shared context, all questions, and all candidates into a single causal sequence and reads option-symbol logits from the native language-model (LM) head.
Although this maximizes context reuse, packing multiple questions and options into a shared causal stream exposes them to unwanted lateral information flow, causing later questions and options to be perturbed by preceding ones, as illustrated in Figure~\ref{fig:intro}(a).
To eliminate cross-question interference, per-question methods such as StartLux-Decision~\cite{zhuang2026startlux} evaluate each question as an independent batch instance, but at the cost of repeatedly encoding the shared context.
Toward prefix reuse, Visual Jev~\cite{yu2026visual} encodes the shared context once before branching into isolated question suffixes.

Despite these advances, existing paradigms remain confined to coarse one- or two-level partitions, creating a fundamental \emph{sharing granularity mismatch} with practical multimodal workloads.
Specifically, real-world decision tasks naturally exhibit a three-level hierarchy: a shared context --- comprising state (e.g., task rules) and target query (e.g., high-resolution images, long documents) --- branches into multiple independent questions, each evaluating a variable set of open-vocabulary candidates.
By relying on coarse partitions rather than decoupling all three levels, prior paradigms conflate context reuse with representational coupling, remaining trapped in a trade-off between sharing efficiency and branch independence.
In particular, even question-granular methods such as StartLux-Decision~\cite{zhuang2026startlux} and Visual Jev~\cite{yu2026visual} still pack all candidates of a question into a single causal suffix scored via fixed option symbols in the native LM head, as shown in Figure~\ref{fig:intro}(b).
This residual intra-question unidirectional causal flow leaves competing candidates asymmetrically coupled --- inducing sensitivity to arbitrary option ordering~\cite{zheng2024large, pmlr-v235-zong24b, pezeshkpour2024large} --- while binding probabilistic readout to a closed symbol vocabulary rather than full candidate semantics.

In light of these observations, we propose \textbf{\M}, a novel \textbf{\underline{Trie}}-structured shared-context \textbf{\underline{Decision}} architecture that shifts the paradigm from trading off reuse against isolation to unified hierarchical decoupling, as depicted in Figure~\ref{fig:intro}(c).
Specifically, \M~ explicitly partitions the \emph{shared context} (state and target query), \emph{questions}, and \emph{candidates} into hierarchically connected blocks governed by two complementary rules: inter-level unidirectional progression and intra-block bidirectional interaction.
Unlike coarse causal paradigms, \M restricts unidirectional information flow strictly to hierarchical progression --- from the shared context to each question and then to its candidate branches --- prohibiting upward feedback to ancestor blocks and lateral mixing across sibling questions and candidates.
Furthermore, to capture holistic intra-unit semantics, \M enables bidirectional visibility within each block across full-attention layers, while preserving branch-isolated causal state propagation in linear-attention layers.
Consequently, hierarchical encoding produces an isolated semantic representation for every candidate.
Subsequently, to capture relative dependencies among competing options, candidates within each question then undergo symmetric, position-free set interaction.
Equipped with these set-contextualized representations, \M naturally bypasses the native LM head and projects each candidate directly to a scalar logit via a shared scoring head, followed by within-question normalization.
This decoupled semantic readout generalizes seamlessly to variable, open-vocabulary candidate sets.
In summary, our contributions are as follows:
\begin{itemize}[leftmargin=*, topsep=2pt, itemsep=0pt]
    \item We revisit existing structured decision models through the lens of a three-level hierarchy and pinpoint an overlooked \emph{sharing granularity mismatch}: coarse causal partitions induce unwanted lateral unidirectional flow, exposing the structural root cause of cross-question interference and asymmetric candidate coupling.
    \item We propose \M, a novel Trie-structured architecture that reconciles multi-level context reuse with tiered branch isolation. By restricting unidirectional flow strictly to inter-level progression and decoupling hierarchical encoding from set-conditioned scoring, \M eliminates cross-branch interference and scales seamlessly to open-vocabulary candidate sets.
    \item Extensive experiments across diverse decision benchmarks validate the efficacy of \M, demonstrating consistent improvements in both decision accuracy and inference efficiency.
\end{itemize}

%% file: sections/3_related_work.tex
\section{Related Work}
\label{sec:related_work}

\subsection{Typed Decision Models}
Structured decision models produce single-pass probability estimates over predefined or open-vocabulary options rather than slow autoregressive generation.
Pioneered by proprietary APIs such as TypeSafe's Jev~\cite{almeida2026jev}, this paradigm has inspired a growing family of open-weight decision models~\cite{sileo-2024-tasksource, zhang2026anyjev, palmer2026kev4b, onejev2026}.
In realistic tasks, however, a lengthy shared context (e.g., high-resolution images, long documents, and task rules) is repeatedly queried by multiple questions, making redundant prefill computationally prohibitive.
Existing methods therefore explore distinct partitioning schemes, yet remain constrained by coarse one- or two-level granularity.
Single-sequence packing methods such as Intern-Decision~\cite{zhu2026intern} concatenate the context, all questions, and all candidates into one causal stream; while maximizing reuse, this induces lateral flow that causes cross-question interference and option-order bias.
Question-granular methods isolate questions --- StartLux-Decision~\cite{zhuang2026startlux} re-encodes the context per question, whereas Visual Jev~\cite{yu2026visual} and related variants~\cite{zhang2026anyjev, palmer2026kev4b, onejev2026} cache the shared context before question suffixes --- yet both pack candidates causally over fixed LM-head symbols, leaving options asymmetrically coupled.

Recent two-level candidate-branching designs mitigate intra-question order bias but remain structurally incomplete.
OmniJev~\cite{omnijev2026} branches question-candidate pairs directly from the context --- forfeiting question reuse, intra-block bidirectionality, and cross-option comparison --- whereas LightDecision-1~\cite{shen2026lightdecision} adds set-level scoring over a merged context-question prefix, but still lacks cross-question context sharing and intra-block bidirectional encoding.
In contrast, \M unifies all three levels (context $\rightarrow$ question $\rightarrow$ candidate) through inter-level unidirectional progression and intra-block bidirectional interaction, reconciling multi-level reuse with tiered branch isolation and decoupled set-conditioned scoring.

\subsection{Prefix Sharing and Structured Attention}
Amortizing redundant prefill computation across branches sharing a common prompt has been extensively studied in autoregressive language modeling, spanning Prefix-LM architectures~\cite{raffel2020exploring}, shared-prefix KV caching and trie-based prompt layout optimization~\cite{zheng2024sglang, gim2024prompt, he2026prefix}, and tree-structured attention for parallel speculative decoding and post-training~\cite{miao2024specinfer, pmlr-v306-zhang26hr}.
In these generative settings, tree masks restrict each branch to token-level causal attention; conversely, enabling full bidirectional attention over prompts typically invalidates shared-prefix KV reuse across descendants~\cite{behnamghader2024llm2vec, go-etal-2026-enabling}.
Meanwhile, block-sparse and segment-level attention designs~\cite{zaheer2020big, long2026block} partition long inputs into contiguous blocks for computational routing, but are not organized around multi-tier semantic decision hierarchies.
\M bridges both lines for multimodal decision-making: by restricting unidirectional flow to inter-level progression along a three-tier Trie while enabling intra-block bidirectional visibility, \M achieves both multi-level reuse and holistic unit-level representation without cross-branch interference.

%% file: sections/4_method.tex
\section{Methodology}
\label{sec:method}

To overcome the sharing granularity mismatch in existing decision models, we propose \textbf{\M}, a Trie-structured shared-context decision architecture that reconciles multi-level context reuse with tiered branch isolation.
We first formulate the three-level multimodal decision problem and analyze why coarse causal partitions induce lateral interference (Section~\ref{sec:preliminary}).
We then present our three-level shared-context encoding mechanism (Section~\ref{sec:encoding}) and decoupled set-conditioned scoring module together with its structural guarantees (Section~\ref{sec:scoring}).
Finally, we describe the unified multi-task training objective and single-pass inference procedure (Section~\ref{sec:train_infer}).

\begin{figure*}[t]
    \centering
    \includegraphics[width=\textwidth]{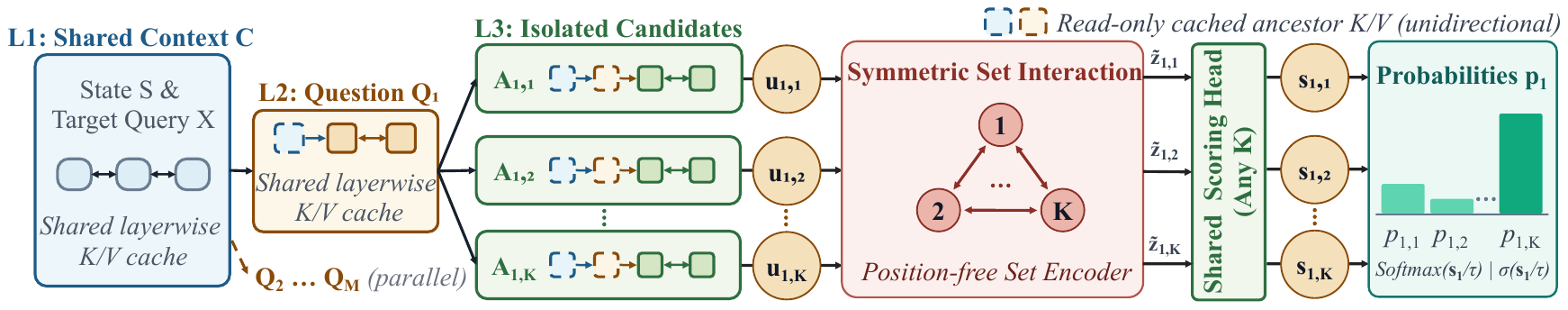}
    \caption{\textbf{Overview of \M.}
    A request is encoded along a three-level Trie ($\mathcal{C} \to Q_i \to A_{i,j}$) with intra-block bidirectional attention and unidirectional ancestor reuse, preventing lateral mixing.
    Candidate states $\mathbf{u}_{i,j}$ then pass through symmetric set interaction and a shared head to yield open-vocabulary logits $s_{i,j}$ and probabilities $\mathbf{p}_i$ (one branch $Q_1$ of $M$ expanded; $K{=}K_1$).}
    \label{fig:method}
\end{figure*}

\subsection{Problem Formulation and Overview}
\label{sec:preliminary}

Consider a multimodal structured decision request organized as a three-level semantic hierarchy: a shared context $\mathcal{C} = (S, X)$ --- comprising task state $S$ (e.g., rules) and target query $X$ (e.g., images, texts, or user information) --- branches into $M$ independent questions $\mathcal{Q} = \{Q_1, \dots, Q_M\}$, where each question $Q_i$ evaluates a variable set of open-vocabulary candidates $\mathcal{A}_i = \{a_{i,1}, \dots, a_{i,K_i}\}$.
The goal is to estimate a probability $p_{i,j} \in [0, 1]$ for every candidate $a_{i,j}$ in a single forward pass.
Existing logit-based paradigms serialize these inputs via a formatting map $\mathcal{G}(\cdot)$ into a causal sequence processed by a backbone $F_\theta(\cdot)$, and read out probabilities over fixed option-symbol tokens $\{v_1, \dots, v_{K_i}\} \subset \mathcal{V}$ through the native language-model (LM) head $\mathbf{W}_{\text{LM}} \in \mathbb{R}^{|\mathcal{V}| \times d}$:
\begin{equation}
p_{i,j} = \frac{\exp\bigl([\mathbf{W}_{\text{LM}} \mathbf{h}_{i,j}]_{v_j}\bigr)}{\sum_{k=1}^{K_i} \exp\bigl([\mathbf{W}_{\text{LM}} \mathbf{h}_{i,k}]_{v_k}\bigr)},
\end{equation}
where $\mathbf{h}_{i,j} \in \mathbb{R}^d$ denotes the hidden state at the readout position of symbol $v_j$.

However, relying on coarse one- or two-level partitions inherently conflates context reuse with representational coupling.
Packing multiple questions or competing options into a shared causal stream subjects sibling units to unwanted lateral unidirectional flow, causing cross-question interference and asymmetric candidate coupling while binding probability readout to a closed option-symbol vocabulary rather than full candidate semantics.
Conversely, evaluating every question--candidate pair independently removes lateral leakage at the cost of discarding both multi-level reuse and relative comparisons among alternatives.

Inspired by this structural tension, \M shifts the paradigm from trading off reuse against isolation to unified hierarchical decoupling, as depicted in Figure~\ref{fig:method}.
Rather than flattening a request into a coarse causal sequence, \M aligns representation learning directly with the three-level semantic tree ($\mathcal{C} \rightarrow Q_i \rightarrow A_{i,j}$).
Specifically, it integrates two complementary designs: (1) a \emph{three-level shared-context encoder} governed by inter-level unidirectional progression and intra-block bidirectional interaction, which enables multi-level state reuse while prohibiting upward feedback and lateral mixing; and (2) a \emph{decoupled set-conditioned scoring module} that models symmetric competition among candidates within each question and projects candidate semantics directly to scalar logits, naturally bypassing $\mathbf{W}_{\text{LM}}$ for variable, open-vocabulary sets.

\subsection{Three-Level Shared-Context Encoding}
\label{sec:encoding}

Existing causal encoders struggle to reconcile sharing with isolation because attention visibility and positional coordinates are both tied to a flat linear sequence.
To break this coupling, \M explicitly partitions each request into hierarchical semantic blocks $\mathcal{B} = \{\mathcal{C}\} \cup \{Q_i\}_{i=1}^M \cup \{A_{i,j}\}_{i=1,j=1}^{M,K_i}$ equipped with the strict ancestor partial order $\mathcal{C} \prec Q_i \prec A_{i,j}$, where each intermediate question block $Q_i$ contains only the question prompt without exposing any candidate text and each leaf block $A_{i,j}$ encodes candidate $a_{i,j}$ in isolation.

Given these semantic blocks, \M governs information flow across hybrid vision--language backbones --- composed of full-attention layers $L_{\text{full}}$ and causal linear-attention layers $L_{\text{lin}}$~\cite{katharopoulos2020transformers, yang2025gated} --- through two coordinated rules.
Let $\beta(u) \in \mathcal{B}$ denote the block containing token $u$.
In every full-attention layer $\ell \in L_{\text{full}}$, \M enforces \emph{inter-level unidirectional progression} and \emph{intra-block bidirectional interaction} via the block-structured visibility mask:
\begin{equation}
M_{uv} =
\begin{cases}
0, & \beta(u) = \beta(v) \;\lor\; \beta(v) \prec \beta(u), \\
-\infty, & \text{otherwise.}
\end{cases}
\end{equation}
Under this rule, $\mathcal{C}$ attends solely within $\mathcal{C}$, $Q_i$ attends to $\{\mathcal{C}, Q_i\}$, and $A_{i,j}$ attends to $\{\mathcal{C}, Q_i, A_{i,j}\}$.
Unidirectional flow is thus confined strictly to downward hierarchical progression --- prohibiting upward feedback to ancestor blocks and lateral mixing across sibling questions or candidates --- while bidirectional visibility within each block captures holistic intra-unit semantics.
In every linear-attention layer $\ell \in L_{\text{lin}}$, tokens remain intra-block causal, and branch-isolated reuse is achieved by initializing each child block's recurrent state $\mathbf{S}^{(\ell)}$ and convolutional context $\mathbf{C}^{(\ell)}$ from its parent's terminal state:
\begin{align}
\bigl(\mathbf{S}^{(\ell)}_{Q_i}(0),\, \mathbf{C}^{(\ell)}_{Q_i}(0)\bigr) &= \bigl(\mathbf{S}^{(\ell)}_{\mathcal{C}}(|\mathcal{C}|),\, \mathbf{C}^{(\ell)}_{\mathcal{C}}(|\mathcal{C}|)\bigr), \nonumber \\
\bigl(\mathbf{S}^{(\ell)}_{A_{i,j}}(0),\, \mathbf{C}^{(\ell)}_{A_{i,j}}(0)\bigr) &= \bigl(\mathbf{S}^{(\ell)}_{Q_i}(|Q_i|),\, \mathbf{C}^{(\ell)}_{Q_i}(|Q_i|)\bigr).
\end{align}
By propagating blocks level by level and reusing cached ancestor key--value tensors and terminal recurrent states across descendants, \M eliminates redundant prefix computation while preserving strict branch isolation and end-to-end differentiability.

Even with isolated attention visibility, naive sequential indexing would leak physical branch ordering through rotary positional embeddings~\cite{su2024roformer}.
\M therefore aligns positional coordinates by tree depth so that sibling questions share an identical starting position, and sibling candidates under the same question likewise share an identical starting position.
Denoting the native multimodal rotary index matrix~\cite{wang2024qwen2} of $\mathcal{C}$ by $\mathbf{P}_{\mathcal{C}} \in \mathbb{N}^{3 \times |\mathcal{C}|}$ with post-context offset $r_{\mathcal{C}} = 1 + \max_{a,t} [\mathbf{P}_{\mathcal{C}}]_{a,t}$, any token at local offset $t \ge 0$ in $Q_i$ or $A_{i,j}$ receives aligned coordinates:
\begin{align}
\mathbf{p}(Q_i, t) &= (r_{\mathcal{C}} + t)\mathbf{1}_3, \nonumber \\
\mathbf{p}(A_{i,j}, t) &= \bigl(r_{\mathcal{C}} + |Q_i| + t\bigr)\mathbf{1}_3,
\end{align}
where $\mathbf{1}_3 = (1, 1, 1)^\top$ is independent of branch identity or batch layout.
From the terminal hidden state $\mathbf{h}^{(L)}_{i,j} \in \mathbb{R}^d$ of each candidate block $A_{i,j}$, we obtain its representation $\mathbf{u}_{i,j} = \mathrm{RMSNorm}(\mathbf{h}^{(L)}_{i,j})$~\cite{zhang2019root}.

\subsection{Decoupled Set-Conditioned Scoring}
\label{sec:scoring}

While hierarchical encoding yields an isolated semantic representation $\mathbf{u}_{i,j}$ for every candidate, scoring each candidate independently cannot capture relative competition among alternatives within a question.
Conversely, projecting hidden states onto fixed option symbols via $\mathbf{W}_{\text{LM}}$ binds scoring to a closed symbol vocabulary and reintroduces order-dependent readout bias.
To capture intra-question candidate dependencies without sacrificing isolation or open-vocabulary generality, \M decouples encoding from a symmetric, set-conditioned scoring module.

Specifically, given the gathered candidate representations $\mathbf{U}_i = [\mathbf{u}_{i,1}, \dots, \mathbf{u}_{i,K_i}]^\top \in \mathbb{R}^{K_i \times d}$ of question $Q_i$, we project them into a compact interaction subspace of width $d_s$ and refine them through a two-layer position-free Transformer encoder~\cite{vaswani2017attention, xiong2020layer}:
\begin{align}
\mathbf{Z}^{(0)}_i &= \mathrm{LayerNorm}(\mathbf{U}_i)\mathbf{W}_{\text{proj}} + \mathbf{1}_{K_i}\mathbf{b}_{\text{proj}}^\top, \\
\widetilde{\mathbf{Z}}_i &= \mathrm{SetEncoder}\bigl(\mathbf{Z}^{(0)}_i;\, \mathbf{M}^{\text{pad}}_i\bigr) = [\tilde{\mathbf{z}}_{i,1}, \dots, \tilde{\mathbf{z}}_{i,K_i}]^\top,
\end{align}
where $\mathbf{M}^{\text{pad}}_i$ masks padded positions for variable cardinality $K_i$.
Because no positional embeddings are injected and interaction is confined strictly within $Q_i$, competing candidates exchange relative evidence symmetrically~\cite{lee2019set} with zero cross-question mixing.

\M then maps each candidate to a scalar logit via a shared scoring head, bypassing $\mathbf{W}_{\text{LM}}$ naturally:
\begin{equation}
s_{i,j} = \mathbf{w}_p^\top \mathbf{u}_{i,j} + b_p + \mathbf{w}_s^\top \tilde{\mathbf{z}}_{i,j} + b_s,
\end{equation}
where $\mathbf{w}_p \in \mathbb{R}^d$ and $\mathbf{w}_s \in \mathbb{R}^{d_s}$.
We initialize $(\mathbf{w}_s, b_s) = (\mathbf{0}, 0)$ so optimization begins from stable pointwise representations before progressively incorporating set-level adjustments.
Operating directly on semantic candidate vectors rather than fixed vocabulary tokens enables \M to generalize seamlessly across open-vocabulary candidate sets.
Crucially, this decoupled formulation endows \M with exact structural guarantees by construction:

\begin{proposition}[Tiered Branch Isolation and Order Invariance]
\label{prop:guarantees}
For any multimodal request $(\mathcal{C}, \mathcal{Q}, \{\mathcal{A}_i\}_{i=1}^M)$ evaluated under exact arithmetic:
(1) the logit vector $\mathbf{s}_i$ of question $Q_i$ depends solely on $(\mathcal{C}, Q_i, \mathcal{A}_i)$ and is strictly invariant to adding, removing, or modifying any sibling question $Q_{i'}$ ($i' \neq i$); and
(2) for any permutation matrix $\mathbf{\Pi} \in \{0, 1\}^{K_i \times K_i}$ reordering $\mathcal{A}_i$, the predicted logits and probabilities satisfy $\mathbf{s}'_i = \mathbf{\Pi}\mathbf{s}_i$ and $\mathbf{p}'_i = \mathbf{\Pi}\mathbf{p}_i$.
\end{proposition}

In brief, neither full- nor linear-attention layers allow attention or recurrent states to cross sibling blocks and $\mathrm{SetEncoder}$ operates strictly per question, establishing (1); meanwhile, candidate-free $Q_i$, isolated candidate encoding with depth-aligned positional coordinates, and position-free set interaction preserve $\mathbf{U}'_i = \mathbf{\Pi}\mathbf{U}_i$ and hence $\mathbf{s}'_i = \mathbf{\Pi}\mathbf{s}_i$, establishing (2).
We empirically validate both properties in Sections~\ref{sec:cross_question_isolation} and~\ref{sec:order_equivariance}.

\subsection{Unified Training and Single-Pass Inference}
\label{sec:train_infer}

To unify heterogeneous decision tasks under a single shared scoring head, we supervise \M with task-appropriate proper scoring objectives.
Let $\mathbf{s}_i = (s_{i,1}, \dots, s_{i,K_i})^\top$ and $\mathbf{y}_i = (y_{i,1}, \dots, y_{i,K_i})^\top$ denote the predicted logits and targets for question $Q_i$, with softmax probabilities $p_{i,j} = \exp(s_{i,j}) / \sum_{k=1}^{K_i} \exp(s_{i,k})$ and binary cross-entropy $\ell_{\text{BCE}}(s, y) = -y\log\sigma(s) - (1-y)\log(1-\sigma(s))$.
We define:
\begin{align}
\mathcal{L}_{\text{choice}} &= -\sum_{j=1}^{K_i} y_{i,j}\log p_{i,j} + \frac{\lambda_{\text{abs}}}{K_i}\sum_{j=1}^{K_i}\ell_{\text{BCE}}(s_{i,j}, y_{i,j}), \\
\mathcal{L}_{\text{binary}} &= \frac{1}{|\Omega_i|}\sum_{j \in \Omega_i}\ell_{\text{BCE}}(s_{i,j}, y_{i,j}), \\
\mathcal{L}_{\text{score}} &= \mathcal{L}_{\text{choice}} + \frac{\lambda_{\text{ord}}}{K_i - 1}\sum_{k=1}^{K_i - 1}\!\left(\sum_{j=1}^{k} p_{i,\pi(j)} - \sum_{j=1}^{k} y_{i,\pi(j)}\right)^2.
\end{align}
Here, $\mathcal{L}_{\text{choice}}$ supports soft targets and incorporates an auxiliary candidate-averaged BCE term ($\lambda_{\text{abs}} = 0.1$) to anchor absolute logit scale beyond softmax's shift invariance; $\mathcal{L}_{\text{binary}}$ handles binary proposition (\texttt{noul}) and multilabel tasks over observed annotations $\Omega_i \subseteq \{1, \dots, K_i\}$; and $\mathcal{L}_{\text{score}}$ introduces an ordinal cumulative-distribution penalty~\cite{hou2016squared} ($\lambda_{\text{ord}} = 0.1$) along indices $\pi$ sorted by rating values $v_{i,j}$.
Question-level losses are aggregated via a weighted mean $\mathcal{L} = \frac{1}{B}\sum_{i=1}^{B} \alpha_i \mathcal{L}_i$ to balance contributions across single- and multi-question requests.

To prevent randomly initialized scoring layers from perturbing pretrained multimodal representations, we adopt a three-stage optimization strategy: Stage~1 freezes the backbone and warms up the set-conditioned scoring module $\Theta_{\text{head}}$; Stage~2 attaches low-rank adapters $\Theta_{\text{LoRA}}$~\cite{hu2022lora} across all language-layer projections (spanning full-attention, linear-attention, and feed-forward modules) and jointly optimizes $\Theta_{\text{LoRA}} \cup \Theta_{\text{head}}$ while keeping the base backbone and vision encoder frozen; and Stage~3 performs an additional core-pool replay epoch over $\Theta_{\text{LoRA}} \cup \Theta_{\text{head}}$ with a re-initialized optimizer and learning-rate schedule.

At inference time, \M evaluates an entire multi-question request $(\mathcal{C}, \mathcal{Q}, \{\mathcal{A}_i\}_{i=1}^M)$ in a single non-autoregressive pass: $\mathcal{C}$ is encoded once to cache its layerwise attention and recurrent states, each question $Q_i$ extends $\mathcal{C}$ once, and all candidate branches $A_{i,j}$ extend their parent $Q_i$ in parallel.
The scoring head maps each candidate set to logits $\mathbf{s}_i$, which are scaled by temperature $\tau > 0$ ($\tau = 1.0$ by default) and converted into task-specific probability estimates via within-question normalization:
\begin{equation}
p_{i,j} =
\begin{cases}
\dfrac{\exp(s_{i,j}/\tau)}{\sum_{k=1}^{K_i}\exp(s_{i,k}/\tau)}, & \text{choice / score,} \\[8pt]
\sigma(s_{i,j}/\tau), & \text{binary / multilabel,}
\end{cases}
\end{equation}
using threshold $0.5$ for binary/multilabel decisions and expected value $\hat{y}_i = \sum_{j=1}^{K_i} p_{i,j} v_{i,j}$ for ordinal scoring.

%% file: sections/5_experiment.tex
\section{Experiments}
\label{sec:experiments}

\subsection{Experimental Setup}
\label{sec:setup}

\noindent\textbf{Benchmarks.}
We evaluate \M across twelve structured decision benchmarks spanning general decision-making, multimodal perception, and downstream task adaptations, covering multiple-choice (\texttt{choice}), binary truth-value (\texttt{noul}), and ordinal rating (\texttt{score}) tasks: 
(i) six general decision suites --- \textit{JevBench} (\textbf{JevB}; \citealp{standhartinger2026jevbench}), \textit{Typed Decisions} (\textbf{Typed}; \citealp{localllama2026typeddecisions}), \textit{DecisionBench} (\textbf{DecB}; \citealp{hannolabs2026decisionbench}), \textit{Procedural Typed Decisions} (\textbf{ProcT}; \citealp{tasksource2026procedural}), \textit{Zh DecisionBench} (\textbf{ZhDec}; \citealp{qin2026zhdecisionbench}), and \textit{JevAltBench} (\textbf{JevAlt}; \citealp{kaya2026jevalt}); 
(ii) two multimodal vision--language suites --- \textit{Visual Decision Bench Image} (\textbf{VDB-I}; \citealp{valen2026visualdecisionbench}) and \textit{Decision Index 0.4.1 Vision} (\textbf{DI-V}; \citealp{decisionindex2026}); 
(iii) one text-only decision suite --- \textit{Decision Index 0.4.1 Text} (\textbf{DI-T}; \citealp{decisionindex2026}); and 
(iv) three downstream benchmarks adapted to typed decision formats --- \textit{ToolACE} (\textbf{Tool}, tool selection; \citealp{liu2025toolace}), \textit{AG News} (\textbf{AG}, four-way classification; \citealp{zhang2015character}), and \textit{WildJailbreak} (\textbf{WildJB}, safety judgment; \citealp{jiang2024wildteaming}). 
Detailed benchmark descriptions and adaptation protocols are provided in Appendix~\ref{app:benchmarks}.

\noindent\textbf{Baselines.}
Categorized by structure, we compare \M against comparable-scale open-weight decision models alongside generative and hosted references: 
(i) \textit{Generative Models}, general-purpose vision--language models without task-specific decision heads: Qwen3.5-9B~\cite{qwen35}; 
(ii) \textit{Hosted Models}, proprietary decision APIs with undisclosed internal architectures: OpenAI Decisions~\cite{openai2026decisions} and Jev-1.14.0~\cite{almeida2026jev}; 
(iii) \textit{Request-Level Joint Models}, which jointly encode the shared context alongside all questions and options of a request within a single sequence: Intern-Decision-4B~\cite{zhu2026intern}, Clef-Flash-9B~\cite{chen2026clef}, and Valen-Decision-1.5-4B~\cite{valen2026decision15}; 
(iv) \textit{Question-Level Isolated Models}, which isolate each question into a standalone sequence while coupling all candidate options within that question: AnyJev-Tacit-4B~\cite{zhang2026anyjev}, Vjev-4B~\cite{yah012026vjev}, Visual-Jev-4B~\cite{yu2026visual}, Kev-4B~\cite{palmer2026kev4b}, JevK5-4B~\cite{serikbay2026jevk5}, and H2O-Lightning-4B~\cite{h2o2026lightning4b}; and 
(v) \textit{Candidate-Level Branching Models}, which branch each candidate independently from a shared context-question prefix prior to set-level candidate scoring: LightDecision-1-4B~\cite{shen2026lightdecision}.

\noindent\textbf{Evaluation Metrics.}
Our primary metric in Table~\ref{tab:main_results} is decision accuracy across the twelve benchmarks, averaged with equal weight across supported suites.
Beyond accuracy, we evaluate structural reliability via top-1 flip rates and probability drift under cross-question bundling and option permutations, inference efficiency via latency, peak GPU memory, and cross-level argmax agreement, and probabilistic quality via soft KL divergence, soft $L_1$ distance, expected calibration error (ECE)~\cite{naeini2015obtaining}, AUROC~\cite{hendrycks2016baseline}, excess area under the risk--coverage curve (E-AURC)~\cite{geifman2019bias}, and coverage at 5\% risk (Cov@5\%Risk)~\cite{el2010foundations, geifman2017selective}.
Formal metric definitions and per-study protocols are provided in Appendices~\ref{app:metrics} and~\ref{app:isolation_details}--\ref{app:calibration_details}.

\noindent\textbf{Implementation Details.}
\M is initialized from Qwen3.5 and trained across $5 \times 8$ H800 in three sequential stages using AdamW with weight decay $0.01$~\cite{loshchilov2019decoupled}.
Each stage runs for 1 epoch with a 5\% linear warmup followed by cosine decay to zero.
In Stage~1, we only train the full scoring module with a global batch size of 32 and a learning rate of $1\times 10^{-4}$.
In Stage~2, we attach zero-initialized LoRA adapters~\cite{hu2022lora} with rank $r = 16$ and scaling factor $\alpha = 32$  to the language model and jointly optimize them with the scoring module using a global batch size of 40, a LoRA learning rate of $2.5\times 10^{-6}$, and a scoring-module learning rate of $1.25\times 10^{-5}$, while keeping all remaining parameters frozen. In Stage~3, we further perform one core-pool replay epoch under the same optimization settings with a re-initialized optimizer and learning-rate schedule to obtain the main model.

\subsection{Main Performance}

\begin{table*}[t]
\centering
\caption{\textbf{Decision accuracy (\%) across twelve benchmarks and cross-question stability.}
Benchmark abbreviations follow Section~\ref{sec:setup}; ``N/S'' denotes unsupported suites, $^\dagger$ closed-weight APIs, and $^\ddagger$ text-only prefix-sharing evaluation.
\textit{+4D Flip} reports top-1 flip rate (\%) under four distractor questions (cf. Table~\ref{tab:cross_question_isolation}).
\textbf{Bold} and \underline{underline} mark the best and second-best results.}
\label{tab:main_results}
\begingroup
\footnotesize\setlength{\tabcolsep}{4.2pt}\renewcommand{\arraystretch}{1.08}
\resizebox{\linewidth}{!}{%
\begin{tabular}{lrrrrrrrrrrrrrc}
\toprule
Model & JevB & Typed & DecB & ProcT & ZhDec & JevAlt & VDB-I & DI-T & DI-V & Tool & AG & WildJB & Avg.$\uparrow$ & \shortstack{+4D \\ Flip (\%) $\downarrow$} \\
\midrule
\multicolumn{15}{l}{\textit{Generative Models}} \\
Qwen3.5-9B & 78.35 & 62.35 & 66.83 & 55.47 & 87.79 & 76.88 & 55.00 & 34.64 & 31.01 & 88.71 & 87.68 & 90.23 & 67.91 & 28.40 \\
\midrule
\multicolumn{15}{l}{\textit{Hosted Models}} \\
OpenAI Decisions$^\dagger$ & 90.04 & 70.60 & 74.72 & 73.90 & 87.58 & 88.17 & 77.47 & 72.63 & 70.06 & 85.81 & 87.25 & 89.05 & 80.61 & 5.80 \\
Jev-1.14.0$^\dagger$ & 88.74 & 74.90 & 73.57 & 82.26 & 89.72 & 90.61 & 85.59 & 80.29 & 79.40 & 90.97 & 89.42 & 96.38 & 85.15 & 2.40 \\
\midrule
\multicolumn{15}{l}{\textit{Request-Level Joint Models}} \\
Intern-Decision-4B & 86.58 & 80.50 & 60.53 & 60.98 & 91.65 & 88.97 & 77.94 & 36.13 & 69.95 & 96.64 & 90.79 & 89.79 & 77.54 & 8.60 \\
Clef-Flash-9B & 82.68 & 70.20 & 78.47 & 67.94 & 90.79 & 90.11 & 82.24 & 78.65 & 73.82 & 81.61 & 90.33 & 85.25 & 81.01 & 8.60 \\
Valen-Decision-1.5-4B & 83.12 & 76.70 & 83.33 & 95.57 & 92.72 & 93.64 & 86.76 & 82.78 & 80.80 & 89.68 & 90.08 & 76.24 & \textbf{85.95} & 13.40 \\
\midrule
\multicolumn{15}{l}{\textit{Question-Level Isolated Models}} \\
AnyJev-Tacit-4B & 70.56 & 63.25 & 47.82 & 56.37 & 86.30 & 77.66 & N/S & 65.60 & N/S & 84.19 & 88.58 & 30.45 & 67.08 & 1.20 \\
Vjev-4B & 60.61 & 57.70 & 54.25 & 56.50 & 79.87 & 75.49 & 74.24 & 59.81 & 63.14 & 87.42 & 88.87 & 83.48 & 70.11 & \textbf{0.00} \\
Visual-Jev-4B & N/S & N/S & N/S & N/S & N/S & N/S & 77.94 & N/S & 66.21 & N/S & N/S & N/S & 72.07 & 0.60\rlap{$^\ddagger$} \\
Kev-4B & 74.03 & 66.20 & 74.66 & 63.13 & 87.15 & 86.47 & N/S & 67.25 & N/S & 87.74 & 89.57 & 93.71 & 78.99 & \textbf{0.00} \\
JevK5-4B & 88.74 & 62.85 & 76.06 & 61.51 & 87.37 & 86.97 & N/S & 71.72 & N/S & 79.68 & 89.01 & 92.85 & 79.68 & \textbf{0.00} \\
H2O-Lightning-4B & 87.45 & 71.50 & 77.42 & 84.23 & 90.58 & 88.56 & 82.06 & 81.98 & 76.31 & 95.16 & 89.62 & 94.84 & 84.98 & \textbf{0.00} \\
\midrule
\multicolumn{15}{l}{\textit{Candidate-Level Branching Models}} \\
LightDecision-1-4B & 88.31 & 67.80 & 74.49 & 66.04 & 86.51 & 87.50 & 82.88 & 72.73 & 73.88 & 88.71 & 89.39 & 85.29 & 80.29 & \underline{0.40} \\
\midrule
\textbf{\M~(Ours)} & 80.22 & 75.95 & 76.41 & 98.32 & 86.10 & 92.59 & 85.24 & 75.65 & 69.98 & 94.86 & 90.56 & 97.02 & \underline{85.24} & \textbf{0.00} \\
\bottomrule
\end{tabular}}
\endgroup
\end{table*}

\begin{table*}[t]
\centering
\caption{\textbf{Ablation study across twelve benchmarks (accuracy, \%).} All variants are trained under the identical two-stage recipe. \textbf{Bold} marks the best result.}
\label{tab:ablation_study}
\begingroup
\footnotesize
\setlength{\tabcolsep}{0pt}
\renewcommand{\arraystretch}{1.08}
\begin{tabular*}{\linewidth}{@{\extracolsep{\fill}}lccccccccccccc}
\toprule
Variant & JevB & Typed & DecB & ProcT & ZhDec & JevAlt & VDB-I & DI-T & DI-V & Tool & AG & WildJB & Avg.$\uparrow$ \\
\midrule
\textbf{\M~(Full)} & \textbf{77.92} & 71.05 & 75.84 & 96.91 & \textbf{85.22} & 92.13 & 84.47 & 75.50 & 69.62 & \textbf{95.48} & 90.83 & \textbf{96.74} & \textbf{84.31} \\
\midrule
w/o Intra-Block Bidirectional & 75.76 & 70.25 & 75.43 & 93.97 & 85.01 & 91.53 & \textbf{85.00} & 58.98 & 69.34 & 90.00 & 90.91 & 95.97 & 81.85 \\
w/o Set Interaction & 74.03 & 71.75 & 74.63 & 96.89 & 82.44 & 91.72 & 84.29 & 75.56 & 69.46 & 94.19 & 90.99 & 96.33 & 83.52 \\
w/ Native LM Head & \textbf{77.92} & 73.00 & \textbf{76.24} & \textbf{97.05} & \textbf{85.22} & 92.09 & 84.82 & 75.44 & \textbf{69.87} & 92.58 & 91.07 & 96.33 & 84.30 \\
w/ LightDecision Head & 75.32 & \textbf{73.20} & 74.89 & 96.91 & 85.01 & \textbf{92.29} & 84.35 & \textbf{75.79} & 69.59 & 93.55 & \textbf{91.12} & 96.61 & 84.05 \\
\bottomrule
\end{tabular*}
\endgroup
\end{table*}

Table~\ref{tab:main_results} summarizes decision accuracy across twelve benchmarks together with cross-question flip rates under four appended distractors.
We draw two main observations from the comparison:

\textbf{(O1) \M establishes the accuracy frontier among strictly interference-free architectures.}
Request-level joint models and proprietary hosted APIs permit lateral causal flow across sibling questions, incurring substantial cross-question instability.
In particular, although Valen-Decision-1.5-4B achieves a slightly higher raw average of 85.95\%, it suffers the most severe cross-question interference among all decision models at a 13.40\% flip rate, revealing that joint-sequence accuracy comes at the cost of compromised branch independence.
By contrast, \M attains 85.24\% average accuracy with 0.00\% cross-question flips --- the highest overall accuracy among all zero-interference systems, surpassing both larger 9B open baselines and proprietary hosted APIs --- demonstrating that three-level hierarchical decoupling reconciles high accuracy with strict branch isolation.

\textbf{(O2) Holistic intra-block encoding drives substantial gains over comparable branching and isolated paradigms.}
Within the candidate-branching family, \M outperforms LightDecision-1-4B by 4.95 percentage points on average, and further surpasses every question-level isolated baseline, including the strongest competitor H2O-Lightning-4B.
These gains validate that intra-block bidirectional interaction and symmetric set-conditioned scoring capture richer candidate semantics than strictly causal within-block encoding.

\subsection{Ablation Study}
\label{sec:ablation}

\begin{table*}[t]
\centering
\caption{\textbf{Cross-question isolation on \textit{Typed Decisions}.}
Relative to single-question inference, \textit{Joint} bundles native sibling questions while \textit{+4D} appends four unrelated distractors;
\textit{Flip (\%)} measures top-1 decision changes, and \textit{Max}/\textit{Mean $|\Delta p|$} measure worst-case and average candidate probability shifts (setup in Appendix~\ref{app:isolation_details}).
\textbf{Bold} and \underline{underline} denote the best and second-best results ($\downarrow$: lower is better).}
\label{tab:cross_question_isolation}
\begingroup
\small
\setlength{\tabcolsep}{0pt}
\renewcommand{\arraystretch}{1.08}
\begin{tabular*}{\linewidth}{@{\extracolsep{\fill}}lcccccc}
\toprule
Model
& \shortstack{Joint\\Flip (\%) $\downarrow$}
& \shortstack{+4D\\Flip (\%) $\downarrow$}
& \shortstack{Joint Max\\$|\Delta p|$ $\downarrow$}
& \shortstack{+4D Max\\$|\Delta p|$ $\downarrow$}
& \shortstack{Joint Mean\\$|\Delta p|$ $\downarrow$}
& \shortstack{+4D Mean\\$|\Delta p|$ $\downarrow$} \\
\midrule
OpenAI Decisions (\texttt{gpt-6-luna}) & 6.40 & 5.80 & 0.8600 & 0.8600 & 0.03207 & 0.03285 \\
Intern-Decision-4B & 8.60 & 8.60 & 0.7591 & 0.7120 & 0.04506 & 0.04580 \\
Valen-Decision-1.5-4B & 12.60 & 13.40 & 0.2777 & 0.3063 & 0.03604 & 0.03968 \\
Visual-Jev-4B & \textbf{0.20} & 0.60 & 0.0456 & 0.0456 & 0.00180 & 0.00320 \\
LightDecision-1-4B & \textbf{0.20} & \underline{0.40} & \underline{0.0213} & \underline{0.0188} & \underline{0.00071} & \underline{0.00156} \\
\midrule
\textbf{\M~(Ours)} & \textbf{0.20} & \textbf{0.00} & \textbf{0.0016} & \textbf{0.0016} & \textbf{0.00018} & \textbf{0.00018} \\
\bottomrule
\end{tabular*}
\endgroup
\end{table*}

\begin{figure*}[t]
\centering
\includegraphics[width=\linewidth]{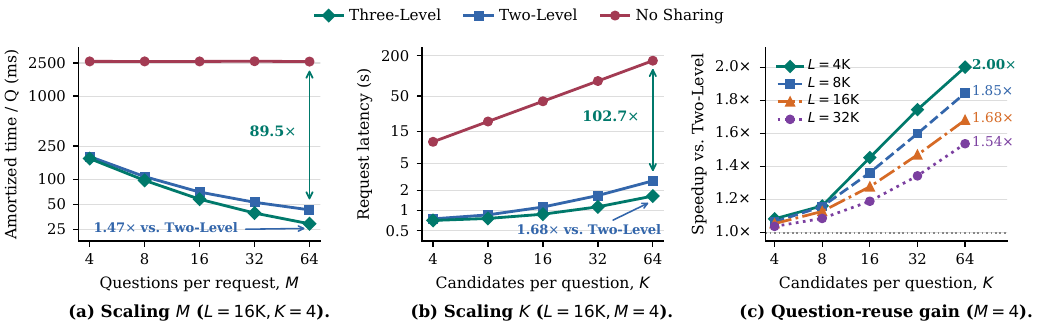}
\caption{\textbf{Ablation study on inference efficiency across sharing levels.}
Comparison of \textit{No Sharing}, context-only \textit{Two-Level} sharing, and full \textit{Three-Level} reuse:
\textbf{(a)}~amortized per-question latency vs.\ question count $M$, \textbf{(b)}~request latency vs.\ candidate count $K$, and \textbf{(c)}~speedup of \textit{Three-Level} over \textit{Two-Level} across context lengths $L$ (setup in Appendix~\ref{app:shared_tree_details}).}
\label{fig:shared_tree_ablation}
\end{figure*}

We analyze the role of each core component in \M and report the results in Table~\ref{tab:ablation_study}.
Specifically, we construct four controlled variants:
\textbf{\ding{172}~w/o Intra-Block Bidirectional}: the eight full-attention layers are reverted to strictly causal intra-block masking while retaining three-level tree isolation;
\textbf{\ding{173}~w/o Set Interaction}: the position-free set encoder is removed;
\textbf{\ding{174}~w/ Native LM Head}: our decoupled scoring module is replaced by the pretrained language-model readout over fixed option symbols; and
\textbf{\ding{175}~w/ LightDecision Head}: our compact set interactor (with $0.60\text{M}$ parameters) is replaced by the heavier bilinear query--option head of LightDecision (with $9.45\text{M}$ parameters).

We observe that \textbf{variant~\ding{172}} incurs the most pronounced performance drop, as restricting each hierarchical block to token-level causality prevents earlier tokens from integrating holistic context and option semantics --- demonstrating that tree-level isolation must be paired with intra-block bidirectional comprehension.
Moreover, \textbf{variant~\ding{173}} exhibits clear degradation, underscoring that isolated candidate encoding alone cannot capture relative competition among alternatives and requires intra-question set interaction to exchange information without inducing positional bias.
Notably, \textbf{variant~\ding{174}} performs on par with the full \M model, directly confirming that our lightweight shared scoring head can fully substitute for the native LM head without sacrificing decision quality --- freeing probability readout from closed symbol vocabularies to natively support open-vocabulary candidate sets.
Finally, \textbf{variant~\ding{175}} yields suboptimal performance despite its substantially larger parameter footprint, indicating that an over-parameterized bilinear projection generalizes less effectively across decision tasks than a compact, position-free residual head.

\subsection{Cross-Question Isolation}
\label{sec:cross_question_isolation}
Packing multiple questions into a coarse causal stream exposes sibling decisions to lateral unidirectional leakage.
To test whether \M's tiered branch isolation eliminates this effect, we evaluate 100 frozen multi-question requests from \textit{Typed Decisions} under \textit{Joint} bundling and \textit{+4D} distractor injection relative to single-question isolated inference, following the protocol in Appendix~\ref{app:isolation_details}.

\begin{figure*}[t]
\centering
\includegraphics[width=\linewidth]{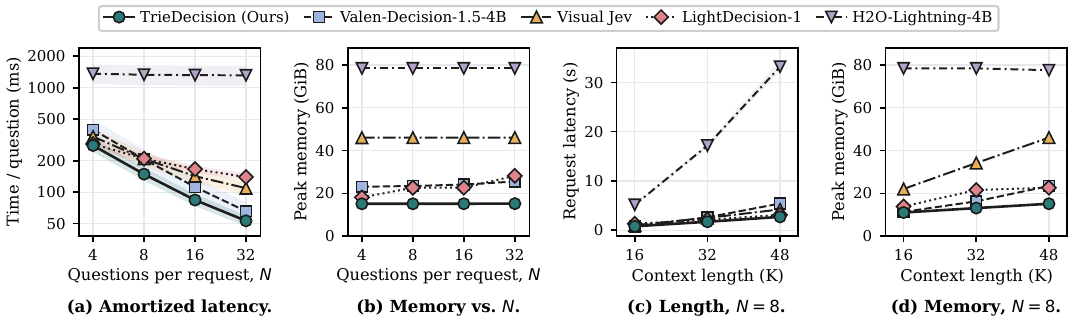}
\caption{\textbf{Long-context efficiency across four baselines on \textit{CUAD} legal contracts.}
\textbf{(a--b)}~Amortized per-question latency and peak GPU memory vs.\ question count $N$;
\textbf{(c--d)}~request latency and peak GPU memory vs.\ natural contract length (setup in Appendix~\ref{app:cuad_efficiency_details}).}
\label{fig:cuad_efficiency}
\end{figure*}

As shown in Table~\ref{tab:cross_question_isolation}, request-level joint baselines --- Intern-Decision-4B, Valen-Decision-1.5-4B, and OpenAI Decisions --- suffer severe cross-question instability, flipping up to 13.40\% of decisions with worst-case probability swings reaching 0.86 as sibling and distractor tokens perturb unrelated queries.
More subtly, although two-level decoupled baselines such as Visual-Jev-4B and LightDecision-1-4B suppress most \textit{Joint} flips, appending four unrelated distractors roughly doubles their mean probability drift and reintroduces decision flips.
By contrast, \M eliminates distractor-induced flips at 0.00\% under \textit{+4D} while holding both worst-case and mean probability shifts completely invariant to distractor injection --- over an order of magnitude tighter than LightDecision-1-4B and two orders of magnitude tighter than joint baselines.
This confirms that restricting unidirectional flow strictly to inter-level progression prevents cross-question interference by construction.

\subsection{Shared-Tree Capability}
\label{sec:shared_tree_efficiency}

To isolate the serving gains of decoupling all three hierarchy levels, we ablate \textit{No Sharing}, context-only \textit{Two-Level} sharing, and full \textit{Three-Level} reuse using identical \M weights across scaling question counts $M$, candidate cardinalities $K$, and context lengths $L$, as illustrated in Figure~\ref{fig:shared_tree_ablation} with full details in Appendix~\ref{app:shared_tree_details}.

\textbf{Compounding latency reduction across both fan-out axes.}
Without prefix reuse, latency scales multiplicatively with $M \times K$ and quickly becomes intractable under long contexts.
Full three-level sharing removes this bottleneck, achieving up to $102.7\times$ lower latency than unshared inference at $K{=}64$ and amortizing per-question latency down to 29.1\,ms at $M{=}64$, as shown in Figure~\ref{fig:shared_tree_ablation}a--b.
Crucially, extending reuse from two levels to three levels eliminates redundant per-candidate question prefill, yielding a $1.54\times$ to $2.00\times$ speedup at high candidate fan-out across context lengths up to 32K tokens, as depicted in Figure~\ref{fig:shared_tree_ablation}c.

\textbf{Bounded memory headroom.}
Because intermediate context and question states are shared rather than replicated across candidate branches, three-level execution keeps peak GPU memory tightly bounded below 13\,GiB across all 256-branch workloads up to 32K tokens, avoiding out-of-memory failures while consistently reducing memory overhead relative to two-level sharing.

\subsection{Candidate Order Equivariance}
\label{sec:order_equivariance}

\begin{table}[t]
\centering
\caption{\textbf{Candidate order equivariance under option permutations on \textit{JevBench} and \textit{DecisionBench}.}
\textit{Selection Flip Rate} and \textit{Questions w/ $\ge 1$ Flip} measure top-1 decision changes across permutations and across questions;
\textit{Worst} and \textit{Mean $L_1$ Drift} measure maximum single-option and average total probability shifts after realigning permutations.
\textbf{Bold} and \underline{underline} denote the best and second-best results ($\downarrow$: lower is better).}
\label{tab:order_equivariance}
\begingroup
\footnotesize
\setlength{\tabcolsep}{2.5pt}
\renewcommand{\arraystretch}{1.08}
\resizebox{\columnwidth}{!}{\begin{tabular}{lcccc}
\toprule
Model
& \shortstack{Selection Flip\\Rate (\%) $\downarrow$}
& \shortstack{Questions w/\\$\ge 1$ Flip (\%) $\downarrow$}
& \shortstack{Worst\\Drift $\downarrow$}
& \shortstack{Mean $L_1$\\Drift $\downarrow$} \\
\midrule
OpenAI Decisions
& 7.83 & 13.0 & 0.7700 & 0.1864 \\
Intern-Decision-4B
& 10.86 & 16.0 & 0.7733 & 0.1519 \\
Valen-Decision-1.5-4B
& 3.50 & 5.5 & 0.2999 & 0.0454 \\
Visual-Jev-4B
& 12.38 & 19.2 & 0.8451 & 0.2168 \\
LightDecision-1-4B
& \textbf{0.00} & \textbf{0.0}
& \underline{6.21e-3}
& \underline{1.38e-4} \\
\midrule
\textbf{\M~(Ours)}
& \textbf{0.00} & \textbf{0.0}
& \textbf{4.35e-6}
& \textbf{1.86e-7} \\
\bottomrule
\end{tabular}}
\endgroup
\end{table}

We next examine whether decoupling candidate encoding from closed-symbol LM-head readout eliminates asymmetric option coupling.
Using 200 frozen single-choice questions with at least four candidates from \textit{JevBench} and \textit{DecisionBench}, we evaluate three non-identity option permutations per question and realign predicted probabilities to original candidate identities before measuring decision flips and probability drift, as formalized in Appendix~\ref{app:order_equivariance_details}.

\begin{table*}[t]
\centering
\caption{\textbf{Soft-distribution calibration and selective prediction on \textit{Typed Decisions}.}
\textit{Soft KL} and \textit{Soft $L_1$} measure divergence from ground-truth soft distributions (overall and on binary \texttt{noul} / ordinal \texttt{score} modes);
\textit{ECE} measures top-1 calibration error; \textit{AUROC} and \textit{E-AURC} evaluate confidence-based error rejection; and \textit{Cov@5\%Risk} gives the maximum coverage auto-accepted at $\le 5\%$ error (setup in Appendix~\ref{app:calibration_details}).
\textbf{Bold} and \underline{underline} denote the best and second-best results ($\downarrow$: lower is better; $\uparrow$: higher is better).}
\label{tab:typed_calibration}
\small
\setlength{\tabcolsep}{0pt}\renewcommand{\arraystretch}{1.08}
\begin{tabular*}{\linewidth}{@{\extracolsep{\fill}}lcccccccc}
\toprule
 & \multicolumn{4}{c}{\textbf{Soft-Distribution Fidelity}} & \multicolumn{4}{c}{\textbf{Selective Prediction \& Calibration}} \\
\cmidrule(lr){2-5} \cmidrule(lr){6-9}
Model & \shortstack{Soft KL\\(All) $\downarrow$} & \shortstack{Soft KL\\(\texttt{noul}) $\downarrow$} & \shortstack{Soft KL\\(\texttt{score}) $\downarrow$} & \shortstack{Soft $L_1$\\(All) $\downarrow$} & \shortstack{ECE\\(\%) $\downarrow$} & \shortstack{AUROC\\(\%) $\uparrow$} & \shortstack{E-AURC\\$\downarrow$} & \shortstack{Cov@5\%\\Risk (\%) $\uparrow$} \\
\midrule
Valen-Decision-1.5-4B & \textbf{0.1265} & \underline{0.0921} & \textbf{0.1295} & \textbf{0.3170} & 11.80 & \textbf{76.30} & \textbf{0.0702} & \underline{28.00} \\
Visual-Jev-4B & 0.6024 & 0.7356 & 0.4567 & 0.6617 & 17.17 & 64.69 & 0.1701 & 6.75 \\
LightDecision-1-4B & 0.3539 & 0.3145 & 0.3621 & 0.5000 & \textbf{5.95} & 66.53 & 0.1471 & 10.15 \\
\midrule
\textbf{\M (Ours)} & \underline{0.1493} & \textbf{0.0853} & \underline{0.1637} & \underline{0.3656} & \underline{9.21} & \underline{75.21} & \underline{0.0851} & \textbf{28.50} \\
\bottomrule
\end{tabular*}
\end{table*}

Table~\ref{tab:order_equivariance} exposes two structural limitations of causal option packing.
First, models that serialize competing options within one causal stream --- Intern-Decision-4B, Valen-Decision-1.5-4B, Visual-Jev-4B, and OpenAI Decisions --- exhibit pronounced option-order bias, flipping up to 12.38\% of permutations and nearly one-fifth of questions with severe probability shifts.
Second, binding readout to a closed symbol vocabulary imposes hard cardinality ceilings that force Intern-Decision-4B and Visual-Jev-4B to drop high-cardinality queries.
While candidate branching in LightDecision-1-4B eliminates hard decision flips, its predicted probabilities still exhibit noticeable drift under option permutations.
\M resolves both limitations simultaneously: pairing branch-isolated candidate encoding with position-free set scoring achieves 0.00\% selection flips across all permutations --- over three orders of magnitude tighter in worst-case drift than LightDecision-1-4B --- while supporting arbitrary open-vocabulary candidate sets.

\subsection{Long-Context Cross-Model Efficiency}
\label{sec:cuad_efficiency}

To assess whether three-level Trie reuse translates into end-to-end serving advantages on realistic long documents, we benchmark \M against four comparable decision models on 51 full-length legal contracts from \textit{CUAD}~\cite{hendrycks2021cuad}, as presented in Figure~\ref{fig:cuad_efficiency} with the measurement protocol detailed in Appendix~\ref{app:cuad_efficiency_details}.

Across both scaling dimensions, \M simultaneously achieves the lowest latency and smallest memory footprint.
As question fan-out scales from $N{=}4$ to $N{=}32$ in Figure~\ref{fig:cuad_efficiency}a--b, \M amortizes shared contract encoding down to 53.2\,ms per question while keeping peak memory virtually flat near 15.2\,GiB, achieving speedups of $1.23\times$ to $24.7\times$ over competing baselines at $1.7\times$ to $5.2\times$ lower memory.
Unlike per-question or coarse-prefix models that duplicate long-context KV caches across queries, reusing shared context and question states across hybrid attention layers prevents memory from growing with question count.
When natural document length expands up to 48K tokens at $N{=}8$ in Figure~\ref{fig:cuad_efficiency}c--d, \M's architectural advantage becomes even more pronounced: competing baselines incur steep latency and memory penalties --- with H2O-Lightning-4B nearing full 80\,GiB GPU saturation and Valen-Decision-1.5-4B running $2.00\times$ slower --- whereas \M sustains sub-3-second request latency under a flat 15.1\,GiB footprint.

\subsection{Calibration and Selective Prediction}
\label{sec:calibration_selective}

We evaluate probabilistic calibration and selective prediction against three baselines on the complete \textit{Typed Decisions} benchmark, as reported in Table~\ref{tab:typed_calibration}, with formal metric definitions detailed in Appendix~\ref{app:calibration_details}.
Two key insights emerge from the results.
\textbf{Branch isolation need not sacrifice soft-distribution fidelity.}
Among isolated and prefix-sharing architectures, baselines relying on closed-symbol LM-head readout or strictly causal within-block encoding suffer pronounced divergence from ground-truth soft probability distributions, whereas \M cuts overall \textit{Soft KL} by more than half relative to LightDecision-1-4B and over fourfold relative to Visual-Jev-4B while ranking first on binary \texttt{noul} truth-value queries.
This indicates that combining intra-block bidirectional encoding with symmetric set-conditioned scoring preserves nuanced relative margins across candidates without requiring cross-question coupling.
\textbf{\M achieves leading selective utility while eliminating cross-question interference.}
Prior architectures face a sharp trade-off: baselines struggle to separate reliable predictions from errors under strict risk budgets, whereas joint encoding in Valen-Decision-1.5-4B improves selective ranking only at the cost of severe cross-question interference, as established in Table~\ref{tab:cross_question_isolation}.
\M breaks this trade-off, attaining the highest coverage of 28.50\% under a 5\% error risk budget and ranking first or second across every metric while preserving strict branch isolation.

%% file: sections/6_conclusion.tex
\section{Conclusion}
\label{sec:conclusion}

In this work, we introduce \textbf{\M}, a Trie-structured shared-context decision architecture that resolves the sharing granularity mismatch in existing single-pass forward decision models.
By explicitly partitioning shared context, multiple questions, and variable candidates into a three-level semantic hierarchy governed by inter-level unidirectional progression and intra-block bidirectional interaction, \M reconciles multi-level context reuse with tiered branch isolation, eliminating lateral mixing across sibling branches.
Simultaneously, it decouples hierarchical encoding from symmetric, set-conditioned direct scoring over semantic candidate representations, naturally bypassing the native language-model head to generalize seamlessly to open-vocabulary candidate sets.
Extensive evaluations across twelve structured decision benchmarks confirm that \M delivers superior performance.

%% file: sections/appendix.tex
\newpage
\appendix
\onecolumn

\crefalias{section}{appendix}

\section{Detailed Experimental Setup}

\subsection{Benchmark Details and Evaluation Protocol}
\label{app:benchmarks}

Table~\ref{tab:benchmark_summary} summarizes the modality, decision types, and evaluation focus of all twelve benchmarks used in Section~\ref{sec:setup}, followed by concise descriptions of each group.

\begin{table}[t]
\centering
\caption{\textbf{Summary of the twelve evaluation benchmarks.} Decision types follow the unified schema (\textit{choice}: single-choice selection; \textit{noul}: binary proposition judgment; \textit{score}: ordinal rating). All suites are evaluated by per-decision hard-label accuracy; $^\dagger$ denotes adapted decision accuracy rather than the official composite Decision Index score.}
\label{tab:benchmark_summary}
\small
\resizebox{\linewidth}{!}{%
\begin{tabular}{lllp{7cm}}
\toprule
\textbf{Benchmark} & \textbf{Modality} & \textbf{Decision Types} & \textbf{Evaluation Focus / Adaptation} \\
\midrule
\multicolumn{4}{l}{\textit{General decision suites}} \\
JevBench & Text & choice, noul, score & General typed decisions across explicit facts, policy, and reasoning \\
Typed Decisions & Text & choice, noul, score & Multi-field structured judgments over shared context states \\
DecisionBench & Text & choice, noul, score & Diverse closed-set reasoning, classification, and rating decisions \\
Procedural Typed Decisions & Text & choice, noul, score & Rule-following and procedural verification under explicit constraints \\
Zh DecisionBench & Text (Zh) & choice, noul, score & Chinese-language structured decisions across all three decision types \\
JevAltBench & Text & choice, noul, score & Alternative structured decision suite testing out-of-template robustness \\
\midrule
\multicolumn{4}{l}{\textit{Multimodal vision--language suites}} \\
Visual Decision Bench Image & Image + Text & choice, noul, score & Visual grounding, attribute judgment, and image-conditioned rating \\
Decision Index 0.4.1 Vision$^\dagger$ & Image + Text & choice & Multimodal visual choice tasks adapted from Decision Index 0.4.1 \\
\midrule
\multicolumn{4}{l}{\textit{Text-only decision suite}} \\
Decision Index 0.4.1 Text$^\dagger$ & Text & choice, noul & Text-only choice and proposition tasks adapted from Decision Index 0.4.1 \\
\midrule
\multicolumn{4}{l}{\textit{Downstream adapted benchmarks}} \\
ToolACE & Text & choice & Function/tool selection formatted as single-choice over candidate tools \\
AG News & Text & choice & Four-way news topic classification formatted as single-choice \\
WildJailbreak & Text & noul & Safety and jailbreak detection formatted as binary proposition judgment \\
\bottomrule
\end{tabular}}
\end{table}

\paragraph{General Decision Suites.}
These six text-based suites evaluate core typed decision-making across \textit{choice}, \textit{noul}, and \textit{score} formats:
\begin{itemize}
    \item[$\triangleright$] \textit{JevBench}: General structured decisions spanning factual extraction, policy routing, and multi-constraint rule following.
    \item[$\triangleright$] \textit{Typed Decisions}: Multi-question requests over shared contexts with both hard labels and reference soft distributions, testing accuracy, isolation, and distributional fidelity.
    \item[$\triangleright$] \textit{DecisionBench}: Broad closed-set judgment, classification, and ordinal rating tasks.
    \item[$\triangleright$] \textit{Procedural Typed Decisions}: Rule-intensive procedural verification and conditional constraint checking.
    \item[$\triangleright$] \textit{Zh DecisionBench}: Chinese-language structured decisions across all three decision types.
    \item[$\triangleright$] \textit{JevAltBench}: Complementary structured decision suite assessing robustness across alternative prompt distributions.
\end{itemize}

\paragraph{Multimodal Vision--Language and Text-Only Suites.}
\begin{itemize}
    \item[$\triangleright$] \textit{Visual Decision Bench Image}: Image--text structured decisions requiring visual perception, attribute comparison, and scene-grounded rating.
    \item[$\triangleright$] \textit{Decision Index 0.4.1 Vision \& Text}: Visual (\textit{choice}) and text-only (\textit{choice}, \textit{noul}) subsets of Decision Index 0.4.1 adapted to our unified single-pass interface.
\end{itemize}

\paragraph{Downstream Adapted Benchmarks.}
\begin{itemize}
    \item[$\triangleright$] \textit{ToolACE}: Function-calling benchmark formatted as single-choice selection over request-specific candidate tool catalogs.
    \item[$\triangleright$] \textit{AG News}: Four-class news topic classification formatted as a four-option \textit{choice} task.
    \item[$\triangleright$] \textit{WildJailbreak}: Safety-moderation benchmark formatted as a binary \textit{noul} judgment on adversarial prompts.
\end{itemize}

\subsection{Baseline Methods}
\label{app:baselines}

Below we summarize the backbone, input partitioning granularity, and readout mechanism of the baselines in Table~\ref{tab:main_results}, grouped by the five-category taxonomy in Section~\ref{sec:setup}.

\paragraph{Generative and Hosted References.}
\begin{itemize}
    \item[$\triangleright$] \textbf{Qwen3.5-9B}~\cite{qwen35}: General-purpose multimodal language model without a specialized decision head, serving as the generative reference.
    \item[$\triangleright$] \textbf{OpenAI Decisions}~\cite{openai2026decisions} and \textbf{Jev-1.14.0}~\cite{almeida2026jev}: Proprietary hosted decision APIs returning typed candidate probability distributions in a single call; parameter counts and internal architectures are undisclosed.
\end{itemize}

\paragraph{Request-Level Joint Models.}
Models packing the shared context with all questions and candidate options of a request into a single sequence:
\begin{itemize}
    \item[$\triangleright$] \textbf{Intern-Decision-4B}~\cite{zhu2026intern}: Adapts Qwen3.5-4B by concatenating the state, images, and all questions into one causal sequence followed by a JSON skeleton with decision markers, reading next-token option-symbol logits from the native LM head.
    \item[$\triangleright$] \textbf{Clef-Flash-9B}~\cite{chen2026clef}: Builds on Qwen3.5-9B with a joint schema head routing evidence across the full request sequence before emitting per-question probabilities.
    \item[$\triangleright$] \textbf{Valen-Decision-1.5-4B}~\cite{valen2026decision15}: Adapts a 4B multimodal backbone to score all questions in a request within a unified pass over structured option layouts.
\end{itemize}

\paragraph{Question-Level Isolated Models.}
Models isolating each question into an independent sequence while serializing all candidates of that question together:
\begin{itemize}
    \item[$\triangleright$] \textbf{AnyJev-Tacit-4B}~\cite{zhang2026anyjev} and \textbf{JevK5-4B}~\cite{serikbay2026jevk5}: Adapt 4B backbones to read per-question option-symbol probabilities directly in a single pass without reasoning traces (evaluated on the 10 text-only suites).
    \item[$\triangleright$] \textbf{Vjev-4B}~\cite{yah012026vjev} and \textbf{Kev-4B}~\cite{palmer2026kev4b}: Adapt Qwen3.5-4B with dedicated option-slot or pointer scoring heads over per-question sequences containing all candidates.
    \item[$\triangleright$] \textbf{Visual-Jev-4B}~\cite{yu2026visual}: Adapts Qwen3-VL-4B by caching the visual context once as a shared prefix and branching into isolated question suffixes scored via the native LM head.
    \item[$\triangleright$] \textbf{H2O-Lightning-4B}~\cite{h2o2026lightning4b}: Adapts Qwen3.5-4B with non-causal full-attention layers and causal linear-attention layers, evaluating each question in a standalone sequence.
\end{itemize}

\paragraph{Candidate-Level Branching Models.}
\begin{itemize}
    \item[$\triangleright$] \textbf{LightDecision-1-4B}~\cite{shen2026lightdecision}: Adapts Qwen3.5-4B by encoding the state and question into a single causal prefix, branching each candidate in parallel, refining options through two set-attention blocks, and scoring via a bilinear query--option head.
\end{itemize}

\subsection{Evaluation Metrics}
\label{app:metrics}

Across our experimental evaluation, metrics span three complementary dimensions:
\begin{itemize}
    \item \textbf{Main Benchmark Decision Accuracy (Table~\ref{tab:main_results}).}
    We report per-suite hard-label accuracy and the unweighted mean (\textit{Avg.}) across all supported suites for each model; failed, timed-out, or format-invalid hard-labeled questions remain in the denominator as incorrect, whereas unsupported suites are excluded from \textit{Avg.}
    \item \textbf{Structural Reliability and Inference Efficiency (Appendices~\ref{app:isolation_details}--\ref{app:cuad_efficiency_details}).}
    Cross-question isolation under bundling and distractor injection is measured via top-1 flip rate and candidate-level probability drift (Appendix~\ref{app:isolation_details});
    shared-tree scaling and execution fidelity are measured via request latency, peak GPU memory, top-1 argmax agreement, and max probability drift (Appendix~\ref{app:shared_tree_details});
    candidate order equivariance is measured via selection flip rate, fraction of questions with $\ge 1$ flip, worst $\ell_\infty$ drift, and mean $L_1$ drift (Appendix~\ref{app:order_equivariance_details}); and
    long-context serving efficiency on \textit{CUAD} is measured via amortized per-question latency, request latency, and peak GPU memory (Appendix~\ref{app:cuad_efficiency_details}).
    \item \textbf{Soft-Distribution Fidelity, Calibration, and Selective Prediction (Appendix~\ref{app:calibration_details}).}
    Distributional alignment and uncertainty utility on \textit{Typed Decisions} are evaluated via \textbf{Soft KL}, \textbf{Soft $L_1$}, \textbf{ECE}, \textbf{AUROC}, \textbf{E-AURC}, and \textbf{Cov@5\%Risk}, all formally defined in Appendix~\ref{app:calibration_details}.
\end{itemize}

\subsection{Architecture and Training Hyperparameters}
\label{app:hyperparams}

Table~\ref{tab:hyperparams} summarizes the architectural dimensions, hybrid attention layout, and three-stage optimization hyperparameters of \M.
In Stage~1, only the scoring module is trained to warm-start candidate scoring while the backbone remains frozen.
In Stage~2, LoRA adapters are applied across all language-layer projections --- full-attention (\texttt{q/k/v/o\_proj}), Gated DeltaNet linear-attention (\texttt{in\_proj\_qkv/z/a/b}, \texttt{out\_proj}), and feed-forward (\texttt{gate/up/down\_proj}) --- and jointly optimized with the scoring module while keeping the vision encoder/projector and base language weights frozen.
In Stage~3, we perform one additional core-pool replay epoch under the identical Stage-2 optimization settings with a re-initialized optimizer and cosine learning-rate schedule to produce the main \M model in Table~\ref{tab:main_results}; all ablation variants in Table~\ref{tab:ablation_study} are evaluated at the matched Stage-2 checkpoint without Stage-3 replay.
During both training and inference, full-attention layers execute exact-length Flash SDPA over token-budgeted child groups without materializing dense quadratic masks.

\begin{table}[t]
\centering
\caption{\textbf{Architectural specifications and three-stage training hyperparameters of \M.}}
\label{tab:hyperparams}
\small
\resizebox{\linewidth}{!}{%
\begin{tabular}{ll|ll}
\toprule
\textbf{Component / Parameter} & \textbf{Value} & \textbf{Training Parameter} & \textbf{Value} \\
\midrule
Backbone & Qwen3.5-4B ($d{=}2560$, $L{=}32$) & Optimizer / Weight Decay & AdamW / $0.01$ \\
Full-Attention Layers $L_{\text{full}}$ & $\{4, 8, 12, 16, 20, 24, 28, 32\}$ & Schedule / Warmup & Cosine decay / 5\% linear \\
Set Interactor ($\mathrm{SetEncoder}$) & 2-layer Pre-LN ($d_s{=}128$, $H{=}4$, FFN 256) & Stage~1 (Head Only) & 1 epoch, BS 32, LR $1{\times}10^{-4}$ \\
LoRA Configuration & $r{=}16$, $\alpha{=}32$, dropout $0.0$ & Stage~2 (LoRA + Head) & 1 epoch, BS 40, LR $2.5{\times}10^{-6}$ / $1.25{\times}10^{-5}$ \\
Max Sequence Length & 49,152 tokens & Stage~3 (Core-Pool Replay) & 1 epoch, BS 40, same LRs (fresh opt./sched.) \\
 &  & Loss Weights ($\lambda_{\text{abs}}, \lambda_{\text{ord}}$) & $0.1$, $0.1$ \\
\bottomrule
\end{tabular}}
\end{table}

\section{Experimental Details for Analysis Studies}

Unless otherwise specified, all local open-weight models in Sections~\ref{sec:cross_question_isolation}--\ref{sec:calibration_selective} are evaluated in inference-only mode on NVIDIA~H800 GPUs (80\,GiB VRAM) with PyTorch~2.10.0 (\texttt{CUDA 12.8}), BF16 backbones, FP32 decision heads, fixed random seed \texttt{seed=70}, and raw temperature $\tau = 1.0$ without post-hoc calibration; OpenAI Decisions (\texttt{gpt-6-luna}) is evaluated via its hosted API on the identical frozen manifests.

\subsection{Cross-Question Isolation}
\label{app:isolation_details}

\paragraph{Cohort and Distractor Construction.}
From \textit{Typed Decisions}, we sample a frozen cohort of 100 multi-question requests ($M \ge 2$; 500 target questions total, 5 per request, \texttt{seed=70}).
Each request is evaluated under three conditions over the identical context $\mathcal{C}$:
(i)~\textit{Isolated} ($M{=}1$, each question submitted alone);
(ii)~\textit{Joint} (all native sibling questions together); and
(iii)~\textit{+4D} (appending four unrelated questions from distinct contexts under collision-free IDs, discarded before scoring).
All six models achieve 100/100 request (500/500 question) coverage; \M is evaluated in FP32 to eliminate low-precision batch-reduction variance.

\paragraph{Formal Metric Definitions.}
For the 500 target questions $\mathcal{Q}$, let $p^{\text{iso}}_q$ and $p^{\text{cond}}_q$ ($\text{cond} \in \{\text{Joint}, \text{+4D}\}$) denote candidate probability vectors aligned strictly by opaque IDs:
\begin{align}
\text{Flip (\%)} &= \frac{100}{|\mathcal{Q}|} \sum_{q \in \mathcal{Q}} \mathbb{I}\!\left[\arg\max_{j}\,p^{\text{cond}}_{q,j} \neq \arg\max_{j}\,p^{\text{iso}}_{q,j}\right], \\
\text{Max } |\Delta p| &= \max_{q \in \mathcal{Q},\, j} \bigl|p^{\text{cond}}_{q,j} - p^{\text{iso}}_{q,j}\bigr|, \qquad
\text{Mean } |\Delta p| = \frac{1}{\sum_{q \in \mathcal{Q}} K_q} \sum_{q \in \mathcal{Q}} \sum_{j=1}^{K_q} \bigl|p^{\text{cond}}_{q,j} - p^{\text{iso}}_{q,j}\bigr|.
\end{align}

\subsection{Shared-Tree Efficiency and Fidelity}
\label{app:shared_tree_details}

\paragraph{Controlled Scaling Workload and Timing.}
Using the longest real passages in \textit{Typed Decisions}, we construct exact-length token prompts for $L \in \{4\text{K}, 8\text{K}, 16\text{K}, 32\text{K}\}$ with normalized 64-token questions $Q_i$ and 32-token candidate branches $A_{i,j}$ (preserving wrapper and terminal scoring tokens).
We evaluate \textit{No Sharing}, \textit{Two-Level}, and \textit{Three-Level} across Sweep~A ($M \in \{4, 8, 16, 32, 64\}$, $K{=}4$) and Sweep~B ($K \in \{4, 8, 16, 32, 64\}$, $M{=}4$) at batch size~1 on a single H800 GPU.
Each grid point executes 2 untimed warmups followed by 5 timed iterations wrapped in \texttt{torch.cuda.synchronize()} (excluding tokenization/I/O); peak memory records \texttt{torch.cuda.max\_memory\_allocated()} after post-warmup reset.
All configurations complete with zero out-of-memory errors.

\paragraph{Execution Fidelity.}
To verify numerical consistency across sharing levels on real inputs, Table~\ref{tab:execution_fidelity} compares \textit{Two-Level} and \textit{Three-Level} against \textit{No Sharing} using identical \M weights on 50 frozen multi-question requests (250 questions) from \textit{Typed Decisions}.
Full three-level sharing attains 96.4\% top-1 argmax agreement ($\max|\Delta p| = 0.1009$) in BF16, slightly exceeding two-level sharing (95.6\%) while delivering the full latency and memory savings.

\begin{table}[t]
\centering
\caption{\textbf{Execution fidelity across sharing levels.}
Evaluated on 50 frozen multi-question requests (250 questions) from \textit{Typed Decisions} using identical \M weights (BF16 backbone, FP32 head) against \textit{No Sharing}.
\textbf{Bold} denotes the best result per column ($\uparrow$: higher is better; $\downarrow$: lower is better).}
\label{tab:execution_fidelity}
\small
\setlength{\tabcolsep}{6pt}
\begin{tabular}{lcc}
\toprule
Sharing Level & Argmax Agreement (\%) $\uparrow$ & Max $|\Delta p|$ $\downarrow$ \\
\midrule
Two-Level & 95.6 & \textbf{0.0874} \\
\textbf{Three-Level (Ours)} & \textbf{96.4} & 0.1009 \\
\bottomrule
\end{tabular}
\end{table}

\subsection{Candidate Order Equivariance}
\label{app:order_equivariance_details}

\paragraph{Cohort and Permutation Protocol.}
We draw a balanced frozen cohort of 200 single-choice questions ($K \ge 4$, \texttt{seed=70}) from \textit{JevBench} and \textit{DecisionBench}.
For each question $(c_1, \dots, c_K)$, we evaluate the original ordering plus three fixed non-identity cyclic shifts $\pi_r(c_1, \dots, c_K) = (c_{r+1}, \dots, c_K, c_1, \dots, c_r)$ ($r \in \{1, 2, 3\}$), preserving all text verbatim and realigning returned probabilities by opaque candidate IDs ($\tilde{p}^{(n,r)} = P_r^\top p^{(n,r)}$).
Questions exceeding a baseline's native option limit are marked unsupported rather than silently truncated: Intern-Decision-4B supports 175/200 ($K \le 62$, 525 permutations) and Visual-Jev-4B supports 167/200 ($K \le 16$, 501 permutations), whereas \M, LightDecision-1-4B, Valen-Decision-1.5-4B, and OpenAI Decisions support all 200 questions (600 permutations).

\paragraph{Formal Metric Definitions.}
Over supported questions $\mathcal{S}$ ($N_{\text{supp}} = |\mathcal{S}|$, $N_{\text{perm}} = 3N_{\text{supp}}$):
\begin{align}
\text{Selection Flip Rate (\%)} &= \frac{100}{N_{\text{perm}}} \sum_{n \in \mathcal{S}} \sum_{r=1}^{3} \mathbb{I}\!\left[\arg\max_{j}\,\tilde{p}^{(n,r)}_{j} \neq \arg\max_{j}\,p^{(n)}_{j}\right], \\
\text{Questions w/ $\ge 1$ Flip (\%)} &= \frac{100}{N_{\text{supp}}} \sum_{n \in \mathcal{S}} \mathbb{I}\!\left[\exists\, r \in \{1,2,3\},\; \arg\max_{j}\,\tilde{p}^{(n,r)}_{j} \neq \arg\max_{j}\,p^{(n)}_{j}\right], \\
\text{Worst Drift} &= \max_{n \in \mathcal{S},\, r} \bigl\|\tilde{p}^{(n,r)} - p^{(n)}\bigr\|_{\infty}, \qquad
\text{Mean $L_1$ Drift} = \frac{1}{N_{\text{perm}}} \sum_{n \in \mathcal{S}} \sum_{r=1}^{3} \bigl\|\tilde{p}^{(n,r)} - p^{(n)}\bigr\|_{1}.
\end{align}

\subsection{Long-Context Cross-Model Efficiency}
\label{app:cuad_efficiency_details}

All five 4B models are benchmarked on 51 full-length commercial legal contracts from \textit{CUAD} without synthetic truncation at batch size~1 on NVIDIA~H800 GPUs.
For question-count scaling (Figure~\ref{fig:cuad_efficiency}a--b), we attach $N \in \{4, 8, 16, 32\}$ questions per contract; for length scaling (Figure~\ref{fig:cuad_efficiency}c--d), we fix $N{=}8$ and group contracts into natural length bins centered at $16\text{K}$, $32\text{K}$, and $48\text{K}$ tokens ($\pm 2\text{K}$).
Latency is measured end-to-end per request with CUDA synchronization after warmups (excluding model loading and disk I/O), and peak memory records total allocated GPU memory; H2O-Lightning-4B runs via its official vLLM bidirectional serving runtime (\texttt{MAX\_LEN=65536}) and reports measured device memory in use.

\subsection{Calibration and Selective Prediction}
\label{app:calibration_details}

We evaluate four local 4B models on the complete \textit{Typed Decisions} benchmark (400 multi-question requests, 2,000 questions: 600 \texttt{choice}, 600 \texttt{noul}, and 800 \texttt{score}) using each model's native multi-question interface at raw temperature $\tau = 1.0$.
For question $n \in \{1, \dots, N\}$, let $p_n \in \Delta^{K_n-1}$ be the predicted candidate distribution, $q_n$ the ground-truth soft distribution, $y_n$ the gold label, $\hat{y}_n = \arg\max_j p_{n,j}$, $c_n = \max_j p_{n,j}$, and $e_n = \mathbb{I}[\hat{y}_n = y_n]$.
We report:
\begin{itemize}
    \item \textbf{Soft KL and Soft $L_1$:} Distributional fidelity against $q_n$, measured by $\mathrm{Soft\ KL} = \frac{1}{N}\sum_{n=1}^N \sum_{j=1}^{K_n} q_{n,j}\log\bigl(q_{n,j}/\max(p_{n,j}, 10^{-12})\bigr)$ (reported overall and for \texttt{noul}/\texttt{score} modes) and $\mathrm{Soft\ }L_1 = \frac{1}{N}\sum_{n=1}^N \|p_n - q_n\|_1$.
    \item \textbf{ECE (\%):} 15-bin equal-width top-label Expected Calibration Error, $\mathrm{ECE} = 100 \sum_{b=1}^{15}\frac{|B_b|}{N}|\mathrm{acc}(B_b) - \mathrm{conf}(B_b)|$.
    \item \textbf{AUROC (\%):} Area under the ROC curve assessing how reliably top-1 confidence $c_n$ separates correct ($e_n{=}1$) from incorrect ($e_n{=}0$) predictions, computed with exact average-rank tie handling.
    \item \textbf{E-AURC and Cov@5\%Risk (\%):} Sorting questions by descending $c_n$ (averaging ties), the selective risk at coverage $k/N$ is $r(k) = \frac{1}{k}\sum_{i=1}^k (1 - e_{(i)})$, yielding $\mathrm{AURC} = \frac{1}{N}\sum_{k=1}^N r(k)$ and excess risk $\mathrm{E\text{-}AURC} = \mathrm{AURC} - \mathrm{AURC}^*$, where $\mathrm{AURC}^*$ is the oracle lower bound. \textit{Cov@5\%Risk} denotes the largest coverage $k/N$ satisfying $r(k) \le 0.05$.
\end{itemize}

\section{Proof of Structural Guarantees}
\label{app:proof}

\begin{proof}[Proof of Proposition~\ref{prop:guarantees}]
We establish both properties by tracing information flow through the $L$-layer hybrid backbone and the decoupled set-conditioned scoring head under exact arithmetic.

\textbf{(1) Cross-Question Independence.}
In every full-attention layer $\ell \in L_{\text{full}}$, the block visibility mask $M_{uv}$ permits tokens in $\mathcal{C}$ to attend only within $\mathcal{C}$, tokens in $Q_i$ only to $\{\mathcal{C}, Q_i\}$, and tokens in $A_{i,j}$ only to $\{\mathcal{C}, Q_i, A_{i,j}\}$.
In every linear-attention layer $\ell \in L_{\text{lin}}$, $\mathcal{C}$ evolves independently, $Q_i$ initializes from $(\mathbf{S}^{(\ell)}_{\mathcal{C}}(|\mathcal{C}|), \mathbf{C}^{(\ell)}_{\mathcal{C}}(|\mathcal{C}|))$, and $A_{i,j}$ initializes from $(\mathbf{S}^{(\ell)}_{Q_i}(|Q_i|), \mathbf{C}^{(\ell)}_{Q_i}(|Q_i|))$.
Moreover, positional coordinates $\mathbf{p}(Q_i, t)$ and $\mathbf{p}(A_{i,j}, t)$ depend solely on $r_{\mathcal{C}}$ and $|Q_i|$.
By induction over $\ell = 1, \dots, L$, no hidden state in $\{\mathcal{C}, Q_i, A_{i,j}\}$ depends on any sibling question $Q_{i'}$ ($i' \neq i$).
Because $\mathrm{SetEncoder}$ and the residual head operate strictly per question over $\mathbf{U}_i$, $\mathbf{s}_i$ is strictly invariant to adding, removing, or modifying any $Q_{i'}$ ($i' \neq i$).

\textbf{(2) Candidate Permutation Equivariance.}
Let $\mathbf{\Pi} \in \{0,1\}^{K_i \times K_i}$ permute the input candidate list $\mathcal{A}_i$.
Because the intermediate question block $Q_i$ contains only the question prompt without exposing any candidate text and opaque candidate IDs do not enter the prompt, $Q_i$ is identical before and after permutation.
Since every candidate branch $A_{i,j}$ attends exclusively to $\{\mathcal{C}, Q_i, A_{i,j}\}$, inherits the identical parent state from $Q_i$ in linear-attention layers, and receives identical depth-aligned positional coordinates $\mathbf{p}(A_{i,j}, t) = (r_{\mathcal{C}} + |Q_i| + t)\mathbf{1}_3$, its terminal representation $\mathbf{u}_{i,j}$ is invariant to its position in $\mathcal{A}_i$, yielding $\mathbf{U}'_i = \mathbf{\Pi}\mathbf{U}_i$.
In the scoring module, row-wise $\mathrm{LayerNorm}$, linear projection, and position-free multi-head self-attention in $\mathrm{SetEncoder}$ are all permutation-equivariant ($\mathrm{Attn}(\mathbf{\Pi}\mathbf{X}) = \mathbf{\Pi}\mathrm{Attn}(\mathbf{X})$), giving $\widetilde{\mathbf{Z}}'_i = \mathbf{\Pi}\widetilde{\mathbf{Z}}_i$.
Finally, applying the row-wise residual head yields $\mathbf{s}'_i = \mathbf{\Pi}\mathbf{s}_i$ and hence $\mathbf{p}'_i = \mathbf{\Pi}\mathbf{p}_i$.
\end{proof}